\documentclass[letterpaper]{article} 
\usepackage{aaai2027}  
\usepackage[hyphens]{url}  
\usepackage{graphicx} 
\usepackage{natbib}  
\usepackage{caption} 
\usepackage{booktabs} 
\usepackage{amsmath}  
\newcommand{\codeurl}{\url{https://huggingface.co/datasets/oosoop-anon/out-of-sight-out-of-place}}

\title{Out of Sight, Out of Place: Colour Survives Occlusion in Video-Language Models, Location Does Not}
\author{Giulio Trovato, Cristian Sbrolli}
\affiliations{
    Politecnico di Milano\\
    giulio.trovato@mail.polimi.it, cristian.sbrolli@polimi.it
}

\begin{document}
\maketitle

\begin{abstract}
When an object is hidden, humans remember both what it looks like and where it is. We ask whether video-language
models (VLMs) do. In rendered scenes, a moving camera passes through a pose from which every object is hidden behind a
block; while all objects are hidden, two of them swap colours or swap places. The hidden frames carry no information
about the change, and every video has a visible twin in which the same change happens in plain view. Models choose
which of two videos contains the change, asked in both orders, which separates a preference for one answer position
from the content signal in the answer scores. Across seven open VLMs from two families (2B--38B), hidden colour swaps
are detected, and Qwen3-VL-32B matches human accuracy on them, whereas hidden place swaps are answered at or near
chance by every VLM, although humans detect them as reliably as colour swaps and the larger models detect visible
ones. A weak trace of hidden place swaps survives in the answer scores, but a position bias that does not shrink with
scale hides it from the answers. A self-supervised video model, V-JEPA~2, detects hidden place swaps only when the
camera orbits the scene. VLMs bind objects to their colour, not to a stable location in the scene when the viewpoint is moving.
\end{abstract}

\section{Introduction}
\label{sec:intro}

\begin{figure*}[t]
  \centering
  \includegraphics[width=\textwidth]{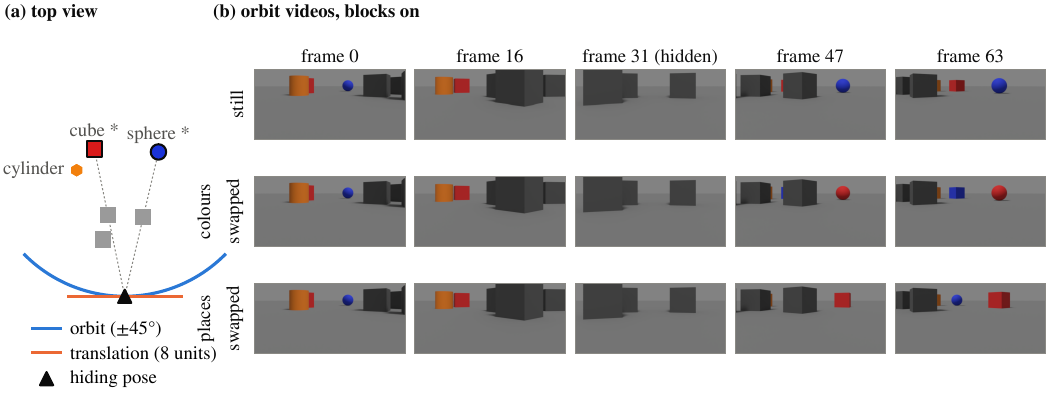}
  \caption{One three-object scene. (a)~Top view: objects (* marks the probed pair), grey blocks and the two camera
  paths, which both pass through the hiding pose, where each object is behind its block. (b)~Its videos with the
  orbiting camera and the blocks on (frames cropped to the floor band). All objects are hidden at the middle of the
  video (frames 30--33). While they are hidden, the probed pair (red cube, blue sphere) keeps its colours and places
  (top), swaps colours (middle) or swaps places (bottom). The first half of the three videos is identical; only what
  is seen after the blocks differs.}
  \label{fig:teaser}
\end{figure*}

When an object disappears behind something, we still know what it looks like and where it is, and we notice if it
comes back with another colour or in another place \citep{baillargeon1985object}. Video-language models (VLMs) are
increasingly used to answer questions about videos, in which objects are routinely hidden by other objects or leave
the view as the camera moves. Even in still images, VLMs often fail to bind attributes and spatial relations to the
right objects \citep{thrush2022winoground,yuksekgonul2023bags,kamath2023whatsup,campbell2024binding}. Whether a
binding they do form survives while the object is hidden, and for which properties, is largely unknown.

Measuring this is harder than it looks, for three reasons. A video question can often be answered from a single frame,
so the occlusion must be controlled frame by frame. When the camera moves, every object moves in the image, so
``where'' must mean a place in the scene, not in the image. And the answers of VLMs to multiple-choice questions are
shaped by a preference for some answer positions \citep{zheng2024large,pezeshkpour2024sensitivity}, so accuracy can
measure the preference rather than what the model saw.

We build a benchmark that controls all three. In rendered scenes with 1--5 objects, a moving camera passes through a
pose from which every object is hidden behind a grey block; while all objects are hidden, two of them swap colours,
swap places, or nothing happens (Figure~\ref{fig:teaser}). The hidden frames are identical across these outcomes, so
they carry no information about the change, and every video has a visible twin, without blocks, in which the same
change happens in plain view. A model sees two videos, the unchanged one and the changed one, and is asked in which
the change happened, in both orders; from the two answer scores we separate the model's preference for a position
from the content signal. We evaluate seven open VLMs from two families (Qwen3-VL and InternVL3.5, 2B--38B), a frozen
self-supervised video model (V-JEPA~2) and human participants.

Colour survives occlusion; location does not (Section~\ref{sec:results}). Qwen3-VL-32B, the best model, answers
94.2\% of hidden colour swaps correctly in both orders but only 32.5\% of hidden place swaps (chance 25\%), although
it answers 93.3\% of the same place swaps in plain view. Its scores still point to the changed video in 83.3\% of
hidden place swaps, but the position bias decides the answer (Section~\ref{sec:bias}). Humans answer 97.0\% of
hidden colour swaps and 98.0\% of hidden place swaps correctly (Section~\ref{sec:human}).

Our contributions are: (1)~a benchmark and scene generator with per-frame visibility guarantees, hidden frames that
carry no information and a matched visible control for every video; (2)~an evaluation protocol for VLMs that
separates position bias from content signal; (3)~a study of seven VLMs across two families and scales, a
self-supervised video model and humans, which shows that the VLMs bind objects to their colour but not to a stable
location. We release the generator, the 960 videos with their visibility records, the prompts, the model scores and the
evaluation code.\footnote{\url{https://github.com/GiulioTrovato/OutOfSightOutOfPlace};
\url{https://huggingface.co/datasets/GiulioTrovato/OutOfSightOutOfPlace}.}
\section{Related Work}
\label{sec:related}

\paragraph{Object permanence and intuitive physics in video models.}
Violation-of-expectation tests for machines follow the developmental literature \citep{baillargeon1985object}:
IntPhys \citep{riochet2021intphys} and IntPhys~2 \citep{bordes2025intphys} score a model's surprise at physically
impossible events, and \citet{garrido2025intuitive} find that self-supervised video prediction (V-JEPA) acquires such
expectations. CATER \citep{girdhar2020cater} studies hidden objects under containment, including a moving camera.
Our test differs in what changes and how it is hidden: the objects are static and only the camera moves, the change
happens while every object is fully hidden, and each hidden video has a visible twin, so that a failure can be
attributed to memory and to a specific property, colour or place.

\paragraph{Binding in VLMs.}
Binding attributes to the right object is a known weakness of VLMs. On still images, models often cannot tell apart
captions that contain the same words in a different order \citep{thrush2022winoground}, attach attributes and
relations to the wrong object, behaving like bags of words \citep{yuksekgonul2023bags}, and confuse basic spatial
relations such as left and right \citep{kamath2023whatsup}. \citet{campbell2024binding} trace failures on
multi-object tasks to the binding problem of cognitive science \citep{treisman1980feature}. These studies test
whether a binding is formed in a single image; we test whether it survives while the object is hidden, separately
for colour and for location.

\paragraph{Spatial reasoning and memory in VLMs.}
VSI-Bench \citep{yang2025thinking} evaluates how multimodal LLMs see, remember and recall spaces from video.
Recent benchmarks control occlusion and viewpoint in synthetic scenes \citep{chen2026triviewbench,zhang2026multiview,zhang2026seeing,suhas2026onescene}.
They test how models integrate several views of a scene or recognise when a view does not suffice, not whether a
specific property of an object is kept while the object cannot be seen, with a visible control for the same change.

\paragraph{Answer bias and paired evaluation.}
LLMs and VLMs prefer some answer positions or option labels independently of the content
\citep{zheng2024large,pezeshkpour2024sensitivity}; calibration against a content-free input \citep{zhao2021calibrate}
and likelihood-ratio scoring \citep{holtzman2021surface} correct for it. Circular evaluation \citep{liu2024mmbench}
asks each question under all option rotations; NaturalBench \citep{li2024naturalbench} and Vinoground
\citep{zhang2024vinoground} pair inputs so that a blind or biased answer cannot score.
Our two-video choice in both orders is a circular evaluation with two options; in addition we decompose the
answer scores into a position bias and a content signal (Section~\ref{sec:bias}).

\section{Benchmark}
\label{sec:benchmark}

\paragraph{Scenes.}
Each scene is rendered with Blender at $512\times512$ pixels, 64 frames at 8 frames per second (8\,s), and stored
losslessly. The camera is at object height (0.5 units, $60^\circ$ field of view) above a uniform grey floor, under a
matte, shaded style with soft shadows. A scene contains $k\in\{1,\dots,5\}$ unit-size objects with distinct shapes
(cube, sphere, cylinder, cone, pyramid) and distinct colours (red, blue, green, yellow, purple, orange). Every object
has its own grey cube (``block'') on the line from the \emph{hiding pose} to the object, so that from the hiding pose
all objects are hidden at once (Figure~\ref{fig:teaser}a).

\paragraph{Lighting without leaks.}
A hidden object can still reveal itself indirectly, through the light it bounces onto the floor and the blocks, or
through its shadow. We therefore make the coloured objects invisible to bounced and reflected light (they are still
shaded and cast shadows): in a pilot with bounced light on, a hidden object's colour changed floor pixels by up to
6/255, and with it off the hidden frames of a colour swap were byte-identical. Shadows reveal only where an object is,
never its colour; the sun is placed behind the camera along the viewing direction of the hiding pose ($58^\circ$
high), so that each shadow falls behind its own object and block.

\paragraph{Camera paths.}
Two paths of 64 frames pass through the hiding pose at mid-video, at constant speed (the camera never stops).
The \emph{orbit} turns around the centre of the scene (radius 10 units, $\pm45^\circ$), always looking at the centre:
the view of the group rotates while the group stays centred.
The \emph{translation} slides the camera sideways (4--8 units, the longest that keeps the probed objects visible,
fixed per layout type) while it keeps facing forward: the objects slide across the image without being seen from a
different side. In both paths every object is hidden in frames 30--33.

\paragraph{Changes.}
For each scene we render four worlds that differ only in the \emph{probed pair} of objects:
$W_0$ (original), $W_1$ (the pair swaps colours), $W_2$ (the pair swaps places) and $W_3$ (both) (Figure~\ref{fig:teaser}b).
With one object ($k=1$) the scene stores a ``ghost'' (a second colour and a second spot on the floor): in $W_1$ the
object takes the ghost's colour, in $W_2$ it moves to the ghost's spot, in $W_3$ both.
A video $h\!\to\!f$ shows world $h$ in frames 0--31 (the \emph{history}) and world $f$ in frames 32--63 (the
\emph{ending}). The switch therefore happens while every object is hidden; $h\!\to\!h$ is the unchanged (``still'')
video. All $4\times4$ combinations are rendered, so every change appears after every history, and a change and its
reverse are both present.

\paragraph{No information in the hidden window.}
The hidden window of a scene is the set of frames in which no occluded object has a visible pixel in any world (from the
renderer's object-index pass) and the RGB images of all worlds differ by at most $4/255$ per pixel (this includes
shadows). Its frames are replaced by the per-pixel mean of the four worlds, so they are identical in all 16 videos
of a scene and carry no information about the history or the ending.

\paragraph{Visible control.}
Every video is also rendered without the blocks, with the same camera path and the same switch at frame 32:
the change then happens in plain view. A failure on hidden videos is interpreted as a memory failure only where the
same model succeeds on their visible twins.

\paragraph{Visibility guarantees.}
The probed objects must be at least 50\% visible and inside the image in at least 8 of frames 0--29 (before they are
hidden) and in at least 8 of frames 34--63 (after), on both camera paths and in every world.
The other objects ($k\geq3$, ``distractors'') never change and only have to appear (same test) in at least 2 frames.
Layouts are drawn at random and checked with projected bounding boxes; the renderer re-measures visibility with
object-index passes.

\paragraph{Dataset size.}
The main dataset varies the number of objects while keeping the probed pair fixed. Starting from a base pair of one of
three layout types: \emph{wide} (cube and sphere far apart), \emph{close} (pyramid and sphere side by side) and
\emph{in line} (cylinder and pyramid nearly one behind the other, whose order flips during the orbit). The $k=1$
scene removes one object of the pair (it becomes the ghost) and the $k=3,4,5$ scenes add $k-2$ distractors with
their own blocks; the camera paths and translation length stay the same. This gives
15 layouts $\times$ 2 paths $\times$ 2 block settings $\times$ 16 history/ending combinations $=$ 960 videos.

\section{Experiments}
\label{sec:experiments}\label{sec:evaluation}

\subsection{Models}

We evaluate seven open VLMs from two families: Qwen3-VL \citep{bai2025qwen3} with 2B, 8B, 30B and 32B parameters
(the 30B model is a mixture of experts with 3B parameters active per token, 30B-A3B), and InternVL3.5
\citep{wang2025internvl3} with 2B, 8B and 38B parameters; we also evaluate the frozen self-supervised video model
V-JEPA~2 ViT-L \citep{assran2025v}, with 0.3B parameters. All weights are frozen and no model is fine-tuned;
the checkpoints are listed in Appendix~\ref{app:impl}.

\subsection{VLMs Protocol: two-video choice}
\label{sec:twovideo}

In preliminary tests we asked questions about a single video, the models gave the same answer to almost every video, whatever the option
order (Appendix~\ref{app:k2}); comparing two videos in both orders lets us separate this preference from the content
(Section~\ref{sec:bias}).
\paragraph{Pairs.}
Let $v_c(h\!\to\!f)$ be the video of condition $c$ (layout, camera path, block setting) with history world $h$ and
ending world $f$. For each condition, history and change $\delta\in\{\text{colours},\text{places},\text{both}\}$ we
form the pair
\begin{equation}
  \big(v_c(h\!\to\!h),\; v_c(h\!\to\!f_\delta)\big),
\end{equation}
where $f_\delta$ is $h$ with the two objects' colours, places or both exchanged ($k=1$: the object's colour, place or
both changed). The two videos are identical up to the change: a still video and a changed one.

\paragraph{Prompts.}
A prompt $\pi(q;v_1,v_2)$ shows two videos, each as its 64 frames after a ``Video 1:'' or ``Video 2:'' header, each
frame preceded by ``Observation $j$, time $t$ seconds'' (about 35k tokens), followed by a question $q$, e.g.
\begin{quote}\small
These are two videos, Video 1 and Video 2, each shown as its frames in order. Both show three colored objects: a cube,
a sphere and a cylinder, on a floor; there may also be gray blocks. The camera moves during the videos.
In which video do the cube and the sphere swap colors? Answer Video 1 or Video 2.
\end{quote}
We ask two questions per pair: $q_\delta$ names the change (``swap colors'', ``swap places'', ``swap both their
colors and their places''; for $k=1$ ``change its color / its place / both''), and $q_{\text{any}}$ does not
(``\ldots did the cube or the sphere change its color or its place?''). Each pair is asked in both orders,
$A=\pi(q;\,v_c(h\!\to\!f_\delta),\,v_c(h\!\to\!h))$ and $B=\pi(q;\,v_c(h\!\to\!h),\,v_c(h\!\to\!f_\delta))$, so the
correct answer is ``Video 1'' in $A$ and ``Video 2'' in $B$. Per model and question: 15 layouts $\times$ 2 paths
$\times$ 2 block settings $\times$ 4 histories $\times$ 3 changes $=$ 720 pairs, i.e.\ 1{,}440 prompts.

\paragraph{Scoring.}
The answer is the candidate (``Video 1'' or ``Video 2'') with the higher log-probability given the prompt; there is
no sampling and no parsing of free text. Both candidates share every token but the last, so
$g=\log P(\text{``Video 1''})-\log P(\text{``Video 2''})$ reduces to the difference of the next-token
log-probabilities of ``1'' and ``2''.
All models run in vLLM \citep{kwon2023vllm} with bf16 weights and activations; the output layer is kept in fp32,
because in bf16 it rounds the logits coarsely enough to produce exact ties between the two answers
(Appendix~\ref{app:impl}).

\begin{table*}[t]
  \centering\small\setlength{\tabcolsep}{3.2pt}
  \begin{tabular}{@{}l@{\hspace{8pt}}rrr@{\hspace{14pt}}rrr@{\hspace{14pt}}rrr@{\hspace{14pt}}rrr@{\hspace{14pt}}rrr@{}}
\toprule
 & \multicolumn{3}{c}{colours} & \multicolumn{3}{c}{places} & \multicolumn{3}{c}{both} & \multicolumn{3}{c}{any, col.} & \multicolumn{3}{c}{any, pl.} \\
\cmidrule(lr){2-4}\cmidrule(lr){5-7}\cmidrule(lr){8-10}\cmidrule(lr){11-13}\cmidrule(lr){14-16}
model & a & s & 1 & a & s & 1 & a & s & 1 & a & s & 1 & a & s & 1 \\
\midrule
\multicolumn{16}{@{}l}{\emph{hidden (blocks on)}} \\
Qwen 2B & 41.7 & 99.2 & 70.8 & 1.7 & 42.5 & 50.8 & 51.7 & 95.8 & 75.4 & 19.2 & 95.8 & 59.6 & 0.0 & 42.5 & 50.0 \\
Qwen 8B & 50.8 & 97.5 & 75.4 & 0.8 & 68.3 & 49.6 & 26.7 & 95.0 & 63.3 & 74.2 & 95.8 & 87.1 & 18.3 & 50.8 & 48.3 \\
Qwen 30B-A3B & 82.5 & 100.0 & 91.2 & 27.5 & 78.3 & 62.9 & 60.8 & 100.0 & 80.4 & 32.5 & 100.0 & 66.2 & 0.0 & 68.3 & 50.0 \\
Qwen 32B & 94.2 & 100.0 & 97.1 & 32.5 & 83.3 & 62.5 & 93.3 & 100.0 & 96.7 & 100.0 & 100.0 & 100.0 & 18.3 & 69.2 & 54.6 \\
InternVL 2B & 2.5 & 51.7 & 45.4 & 0.8 & 33.3 & 42.9 & 0.0 & 54.2 & 45.8 & 12.5 & 60.8 & 52.9 & 0.0 & 36.7 & 39.6 \\
InternVL 8B & 18.3 & 87.5 & 58.8 & 1.7 & 46.7 & 50.0 & 18.3 & 73.3 & 57.1 & 18.3 & 74.2 & 57.1 & 0.0 & 49.2 & 49.2 \\
InternVL 38B & 10.8 & 98.3 & 55.4 & 10.8 & 60.0 & 51.2 & 20.8 & 97.5 & 60.4 & 58.3 & 90.0 & 76.2 & 10.0 & 45.0 & 48.8 \\
\midrule
\multicolumn{16}{@{}l}{\emph{visible (blocks off)}} \\
Qwen 2B & 72.5 & 100.0 & 86.2 & 42.5 & 89.2 & 70.8 & 95.0 & 100.0 & 97.5 & 53.3 & 100.0 & 76.7 & 2.5 & 85.0 & 51.2 \\
Qwen 8B & 100.0 & 100.0 & 100.0 & 60.0 & 91.7 & 77.1 & 95.8 & 100.0 & 97.9 & 100.0 & 100.0 & 100.0 & 82.5 & 89.2 & 88.3 \\
Qwen 30B-A3B & 99.2 & 100.0 & 99.6 & 78.3 & 91.7 & 87.9 & 92.5 & 100.0 & 96.2 & 97.5 & 100.0 & 98.8 & 58.3 & 87.5 & 76.2 \\
Qwen 32B & 100.0 & 100.0 & 100.0 & 93.3 & 95.0 & 94.6 & 100.0 & 100.0 & 100.0 & 100.0 & 100.0 & 100.0 & 90.8 & 94.2 & 93.3 \\
InternVL 2B & 28.3 & 83.3 & 63.8 & 1.7 & 40.0 & 48.3 & 32.5 & 81.7 & 65.0 & 39.2 & 89.2 & 69.2 & 2.5 & 35.0 & 41.7 \\
InternVL 8B & 44.2 & 100.0 & 72.1 & 53.3 & 92.5 & 74.2 & 51.7 & 100.0 & 75.8 & 58.3 & 100.0 & 79.2 & 55.0 & 92.5 & 75.4 \\
InternVL 38B & 97.5 & 100.0 & 98.8 & 64.2 & 95.0 & 79.6 & 94.2 & 100.0 & 97.1 & 95.8 & 100.0 & 97.9 & 70.0 & 90.8 & 82.5 \\
\bottomrule
\end{tabular}
  \caption{Two-video choice, pooled over 1--5 objects (120 pairs per cell). For each question: \emph{a}, \% of pairs
  answered correctly in both orders (chance 25\%); \emph{s}, \% of pairs whose content signal points to the changed
  video, $s>0$ (chance 50\%); \emph{1}, \% answered correctly in a single order, averaged over the two orders (chance
  50\%). \emph{colours}, \emph{places}, \emph{both}: the question that names the change, on the pairs with a colour
  swap, a place swap or both; \emph{any, col.} / \emph{any, pl.}: the question that asks only whether the objects
  changed, on the colour-swap / place-swap pairs. Hidden: blocks on, the change happens while every object is hidden;
  visible: the same videos without blocks.}
  \label{tab:main}
\end{table*}

\subsection{VLMs Position bias and content signal}
\label{sec:bias}

Let $g_A$ and $g_B$ be the score gaps of the same pair in the two orders, $A$ with the changed video first. $b$ is the \emph{position bias} (positive: towards ``Video 1'') and $s$ the \emph{content signal}
(positive: towards the changed video).
A preference for a position adds the same amount $b$ to both gaps; the content adds $s$ in order $A$ and $-s$ in
order $B$, because the correct answer moves. From $g_A=b+s$ and $g_B=b-s$:
\begin{equation}
  b=\frac{g_A+g_B}{2},\qquad s=\frac{g_A-g_B}{2}.
\end{equation}
 The model answers correctly in both orders exactly when $s>|b|$, and gives
the same answer in both orders when $|b|>|s|$. We report two numbers per condition (Table~\ref{tab:main}):
\begin{itemize}
  \item \textbf{answer}: the fraction of pairs answered correctly in both orders ($s>|b|$; chance 25\%), the model's
        actual answers, equivalent to circular evaluation with two options \citep{liu2024mmbench};
  \item \textbf{score}: the fraction of pairs whose signal points to the changed video ($s>0$; chance 50\%), i.e.\ what
        the scores encode once the position preference is removed.
\end{itemize}
Table~\ref{tab:main} also gives the accuracy in a single order, averaged over the two orders (chance 50\%), which is
the number comparable with the human baseline (Section~\ref{sec:human}).
Each condition (question $\times$ block setting $\times$ number of objects) has 24 pairs
(3 layouts $\times$ 2 paths $\times$ 4 histories); pooled over the number of objects, 120. A one-sided binomial
test ($p<0.05$) needs at least 11 of 24 or 39 of 120 answers, and 17 of 24 or 70 of 120 scores, to be above
chance; we call results below these counts \emph{at chance}. $b$ and $s$ are log-probability differences;
their scale differs between models, so we compare $b$ with $s$ within a model.

\subsection{V-JEPA~2 readout: surprise}
\label{sec:vjepa}

For V-JEPA~2 we use its own pre-training task, predicting the representation of future frames, as a
violation-of-expectation readout \citep{garrido2025intuitive}. The context encoder sees frames 0--31 (the history,
which is identical for the still and the changed video) and the predictor predicts the representation of frames
32--63 (16 tubelets of 2 frames, $N=256$ tokens each). With $\hat z_{t,i}(v)$ the prediction and $z_{t,i}(v)$ the
layer-normalised target-encoder feature ($D$ channels) of token $i$ in future tubelet $t$ of video $v$, the surprise is
\begin{equation}
  S(v)=\frac{1}{|W|}\sum_{t\in W}\frac{1}{ND}\sum_{i=1}^{N}\big\|\hat z_{t,i}(v)-z_{t,i}(v)\big\|_1 ,
\end{equation}
where $W$ holds the first 4 tubelets in which the objects are visible again after the change, where the change signal
is concentrated. This window was fixed in preliminary tests; the readout over all 16 future tubelets gives the same
picture (Appendix~\ref{app:vjepa}). A pair is correct when $S\big(v_c(h\!\to\!f_\delta)\big)>S\big(v_c(h\!\to\!h)\big)$
(chance 50\%; 12 pairs per condition: 3 layouts $\times$ 4 histories, per camera path).

\subsection{Human evaluation}
\label{sec:human}

Participants answer the same two-video question in a browser. Each trial plays Video~1 and then Video~2 once, at
$512\times512$ pixels and 8 frames per second; as in the model prompt, the question appears only after both videos.
It is followed by a confidence rating (sure, fairly sure, guessing). Each pair is shown in one order, chosen at random,
so chance is 50\%. After two visible practice trials with feedback, each participant answers 40 hidden trials
(colours or places $\times$ 1--5 objects $\times$ 2 camera paths, two layout types per combination) and 8 visible
trials that serve as an attention check, in random order. Participants with fewer than 6 of the 8 visible trials
right are excluded; this rule was fixed before data collection. The videos are re-encoded for the browser
(H.264; mean difference to the lossless frames 0.3/255).
All participants passed the attention check. Since a participant gives one answer to one order of a pair, we
compare them with the models' accuracy in a single order, averaged over the two orders (chance 50\%;
Table~\ref{tab:main} and Appendix~\ref{app:human}).

\section{Results and Discussion}
\label{sec:results}\label{sec:discussion}

\begin{figure}[t]
  \centering
  \includegraphics[width=\columnwidth]{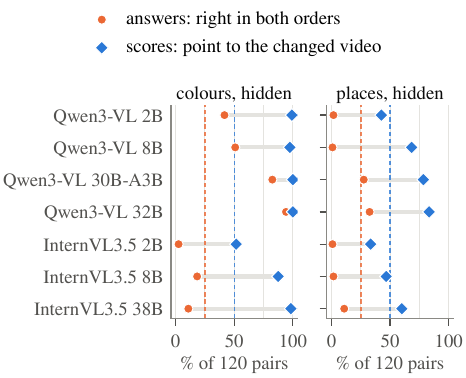}
  \caption{Answers against scores for hidden changes, pooled over 1--5 objects (120 pairs per model). Answers: \% of
  pairs answered correctly in both orders (orange circles; chance 25\%, orange dashed); scores: \% of pairs whose
  scores point to the changed video (blue diamonds; chance 50\%, blue dashed). The distance between the two marks is
  what the position bias hides.}
  \label{fig:scores}
\end{figure}

\paragraph{Colour survives occlusion; place does not.}
When the swap happens behind the blocks, the scores of every Qwen3-VL model point to the changed video in 98--100\%
of colour swaps, and Qwen3-VL-32B and 30B-A3B also answer 94\% and 82\% of them correctly in both orders
(Table~\ref{tab:main}, Figure~\ref{fig:scores}). For hidden place swaps, no model answers more than 32\% of pairs
correctly in both orders (Qwen3-VL-32B; all other models at chance), although the models from 8B up answer 53--93\%
of the same swaps in plain view. Humans detect both: they answer 97.0\% of hidden colour swaps and 98.0\% of hidden
place swaps correctly (Table~\ref{tab:human} in the appendix), whereas in the same single-order measure the best VLM
reaches 97.1\% on colours (Qwen3-VL-32B) but 62.9\% on places (Qwen3-VL-30B-A3B; Table~\ref{tab:main}). A colour swap and a place swap leave the same colours and the same occupied places in the scene; only the
pairing changes. Detecting either change therefore requires a binding: of each object to its colour, or of each
object to its place. The VLMs keep the first binding through the hidden window and lose the second; humans keep both.
Consistently, swaps of both colour and place are detected about as well as colour swaps alone (hidden scores
95--100\% for Qwen3-VL, 98\% for InternVL3.5-38B).

\paragraph{Place is weak already in plain view.}
The weakness does not start with the hiding. With the blocks removed, colour swaps are answered correctly in both
orders by every Qwen3-VL model from 8B up (99--100\%) and by InternVL3.5-38B (98\%), place swaps less often (93\% by
Qwen3-VL-32B, 53--78\% by the other models from 8B up). The clearest case is a single object moved to another spot
on the floor (Table~\ref{tab:k1}). Dense scale helps with place: in plain view, the dense models from 8B up answer 45.8--75.0\% of pairs correctly,
while the 2B models and the mixture-of-experts model, with 3B parameters active per token, answer 0--16.7\%
(Qwen3-VL-2B answers ``Video 1'' on all 96 prompts); three wordings that refer to the floor rather than to the image
change this for only two models. Hidden, no model detects it: the scores are at chance (37.5--58.3\%) for every model
and wording. Hiding thus turns a weak spatial encoding into an almost absent one. The single object also shows what
the place signal with two or more objects can rest on: when two objects of different colours swap places, the colour
at each location changes as well, so a model that remembers ``red on the left'' can detect the swap without a
location for each object. A single object moved to an empty spot offers no such shortcut.

\begin{table}[t]
  \centering\small\setlength{\tabcolsep}{2.5pt}
  \begin{tabular}{@{}ll cccc cccc@{}}
\toprule
 & & \multicolumn{4}{c}{hidden (blocks on)} & \multicolumn{4}{c}{visible (blocks off)} \\
\cmidrule(lr){3-6}\cmidrule(l){7-10}
model & & Q0 & Q1 & Q2 & Q3 & Q0 & Q1 & Q2 & Q3 \\
\midrule
\multicolumn{10}{@{}l}{\emph{Qwen3-VL}} \\
2B & ans. & 0.0 & 0.0 & 0.0 & 0.0 & 0.0 & 0.0 & 0.0 & 0.0 \\
 & score & 45.8 & 50.0 & 45.8 & 50.0 & 54.2 & 54.2 & 54.2 & 54.2 \\
8B & ans. & 4.2 & 4.2 & 0.0 & 16.7 & 54.2 & 50.0 & 45.8 & 50.0 \\
 & score & 45.8 & 45.8 & 37.5 & 41.7 & 58.3 & 62.5 & 58.3 & 50.0 \\
30B-A3B & ans. & 0.0 & 4.2 & 0.0 & 4.2 & 0.0 & 0.0 & 0.0 & 16.7 \\
 & score & 50.0 & 50.0 & 37.5 & 45.8 & 62.5 & 62.5 & 54.2 & 62.5 \\
32B & ans. & 37.5 & 50.0 & 20.8 & 20.8 & 66.7 & 70.8 & 83.3 & 66.7 \\
 & score & 54.2 & 54.2 & 54.2 & 50.0 & 75.0 & 83.3 & 91.7 & 70.8 \\
\midrule
\multicolumn{10}{@{}l}{\emph{InternVL3.5}} \\
2B & ans. & 0.0 & 0.0 & 0.0 & 0.0 & 0.0 & 12.5 & 4.2 & 0.0 \\
 & score & 54.2 & 50.0 & 45.8 & 37.5 & 41.7 & 41.7 & 33.3 & 33.3 \\
8B & ans. & 8.3 & 0.0 & 16.7 & 12.5 & 45.8 & 41.7 & 16.7 & 58.3 \\
 & score & 45.8 & 58.3 & 58.3 & 58.3 & 75.0 & 75.0 & 75.0 & 75.0 \\
38B & ans. & 8.3 & 16.7 & 25.0 & 8.3 & 75.0 & 66.7 & 66.7 & 70.8 \\
 & score & 45.8 & 50.0 & 50.0 & 50.0 & 75.0 & 75.0 & 75.0 & 75.0 \\
\bottomrule
\end{tabular}
  \caption{One object, place change, four wordings of the question: \% of pairs (24 per cell). \emph{ans.}: answered
  correctly in both orders (chance 25\%); \emph{score}: scores point to the changed video (chance 50\%). Q0: ``In which
  video does the \emph{X} change its place?''; Q1: ``\ldots is the \emph{X} moved to a different spot on the floor?'';
  Q2: ``\ldots does the \emph{X} suddenly jump to a different spot on the floor?''; Q3: ``Ignoring the camera motion,
  \ldots at a different spot on the floor at the end of the video than at the start?''.}
  \label{tab:k1}
\end{table}

\paragraph{The position bias hides a weak place signal.}
Place information is weak, not absent: on hidden place swaps, the scores of four models point to the changed video more often than chance (Qwen3-VL-8B,
30B-A3B and 32B: 68--83\%; InternVL3.5-38B: 60\%), while their answers stay at or near chance
(Figure~\ref{fig:scores}). A colour swap moves the scores far enough to overcome the preference for one answer
position in most pairs; a place swap does not, so the model gives the same answer in both orders. The same mechanism
can hide a strong signal: InternVL3.5-38B's scores point to the changed video in 98\% of hidden colour swaps, but it
answers only 11\% of them correctly in both orders, because for 2--5 objects its median position bias (2.7--3.6
nats) exceeds its median signal (1.4--2.4 nats). The bias does not shrink with model size: the largest median bias
is Qwen3-VL-8B's (10.6 nats), and InternVL3.5-38B's is larger than InternVL3.5-2B's in 9 of the 10 hidden
conditions. Answer accuracy therefore underestimates what the models keep, and asking each pair in both orders, at
the cost of one extra prompt, separates the two. The wording points the same way: a question that does not name the
change (``\ldots did the cube or the sphere change its color or its place?'') lowers the scores most for hidden place
swaps, where the signal is weakest (Qwen3-VL-32B from 83 to 69\%, InternVL3.5-38B from 60 to 45\%;
Table~\ref{tab:main}).

\begin{figure}[!tb]
  \centering
  \includegraphics[width=\columnwidth]{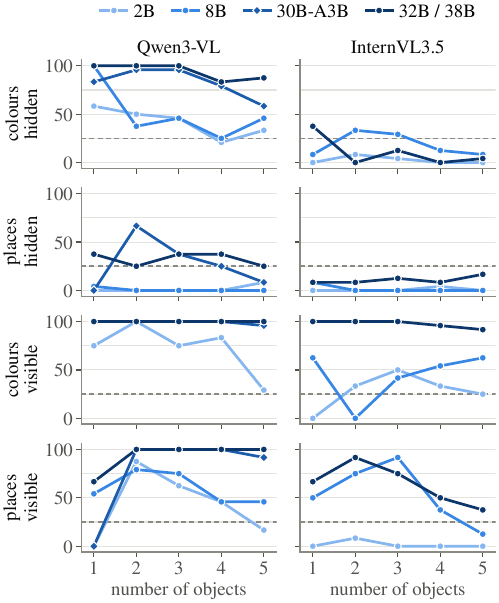}
  \caption{Answers against the number of objects: \% of pairs answered correctly in both orders (24 pairs per point;
  dashed: chance, 25\%). Rows: change and block setting; columns: model family; light to dark: small to large model
  (diamonds: the mixture-of-experts model).}
  \label{fig:sizes}
\end{figure}

\paragraph{More objects, fewer correct answers.}
Hidden colour swaps are answered correctly in both orders less often as objects are added (Figure~\ref{fig:sizes}):
Qwen3-VL-32B from 100\% with 1--3 objects to 83--88\% with 4--5, 30B-A3B from 96\% with 2--3 to 58\% with 5. The
scores of every Qwen3-VL model stay at 88\% or more for every number of objects (Table~\ref{tab:app_k}), so the
colour is still encoded, but less often strongly enough to overcome the position bias. Hidden place swaps are
detected best with two or three objects (Qwen3-VL-30B-A3B: scores 100\% with 2 objects, 71--83\% with 4--5), and so
are visible ones (Qwen3-VL-2B: 88\% with 2 objects, 17\% with 5).

\begin{table}[!tb]
  \centering\small\setlength{\tabcolsep}{4pt}
  \begin{tabular}{@{}l ccccc@{}}
    \toprule
    & \multicolumn{5}{c}{objects} \\
    \cmidrule(l){2-6}
    change & 1 & 2 & 3 & 4 & 5 \\
    \midrule
    \multicolumn{6}{@{}l}{\emph{hidden, orbit}} \\
    colours & 91.7 & 66.7 & 83.3 & 75.0 & 83.3 \\
    places  & 91.7 & 66.7 & 83.3 & 66.7 & 75.0 \\
    \multicolumn{6}{@{}l}{\emph{hidden, translation}} \\
    colours & 83.3 & 75.0 & 75.0 & 75.0 & 83.3 \\
    places  & 41.7 & 25.0 & 25.0 & 41.7 & 41.7 \\
    \midrule
    \multicolumn{6}{@{}l}{\emph{visible, orbit}} \\
    colours & 83.3 & 100.0 & 100.0 & 100.0 & 83.3 \\
    places  & 100.0 & 100.0 & 100.0 & 100.0 & 100.0 \\
    \multicolumn{6}{@{}l}{\emph{visible, translation}} \\
    colours & 100.0 & 100.0 & 100.0 & 100.0 & 91.7 \\
    places  & 100.0 & 100.0 & 100.0 & 100.0 & 91.7 \\
    \bottomrule
  \end{tabular}
  \caption{V-JEPA~2-L surprise test: \% of pairs in which the changed video is more surprising than the still video
  with the same history. 12 pairs per cell, so steps of 8.3 points; chance 50\%, above chance from 83.3\% (10 of 12).
  Event-aligned readout (Section~\ref{sec:vjepa}).}
  \label{tab:vjepa}
\end{table}

\paragraph{The camera path matters for place, not for colour.}
Split by camera path (60 pairs each), the scores of hidden place swaps are higher with the orbit than with the
translation for every model whose scores are above chance (e.g.\ Qwen3-VL-30B-A3B: 85 vs.\ 72\%; InternVL3.5-38B: 72
vs.\ 48\%), while hidden colour swaps get 95--100\% on both paths. V-JEPA~2 shows the same split more sharply
(Table~\ref{tab:vjepa}): it detects visible changes almost perfectly and hidden colour swaps on both paths (80.0\%
with the orbit, 78.3\% with the translation), but hidden place swaps only with the orbit (76.7\% vs.\ 35.0\%).
We propose that the difference between colour and place comes from the moving camera. An object's colour is the same
from every viewpoint; its position in the image changes in every frame. Detecting a colour swap only requires
comparing what is seen before and after the hiding (a red cube, then a blue cube); detecting a place swap requires a
location in the scene, which means separating the motion of the objects from that of the camera. In the VLMs we
test, colour is part of the content of the visual tokens, which attention can match across frames, while position
enters mainly through positional encodings defined in image coordinates for each frame, and nothing in their
training asks for a scene-centred map. Three observations agree with this account. The camera path changes how often place swaps are detected, but not
colour swaps. In preliminary tests on
still images, Qwen3-VL-2B and InternVL3.5-2B named the side on which each object stood in 14--16 of 16 images, so a
position can be read from a single view. And V-JEPA~2's success with the orbit shows that the frames carry the
information; its failure with the translation suggests that the two paths differ in how much they reveal about a
hidden place swap, not only in how the VLMs read them. V-JEPA~2 is read out by surprise, not by a verbal answer, so
we do not rank it against the VLMs.

\paragraph{Limitations.}
The scenes are synthetic, with up to five simple objects on a plain floor. We test two open VLM families and a single
prompt format (two videos of 64 frames, about 35k tokens); other frame counts and resolutions are untested. Each
condition has 24 pairs, so differences of a few pairs within a condition are within noise. The camera motion both
hides the objects and changes the viewpoint, and the two cannot be separated without changing the dataset: with a
still camera, the objects can only be hidden by an occluder that moves, which adds scene dynamics the benchmark does
not evaluate, or by removing them from view in a way no real scene does (e.g.\ blank frames); the account above
therefore remains a hypothesis. The human baseline serves as a reference for what the videos allow, not as a model
of human memory.
\section{Conclusion}
\label{sec:conclusion}

We introduced a benchmark in which objects are hidden while a camera moves and two of them swap colours or places,
with a visible twin for every video and a protocol that separates position bias from content signal. Seven open
VLMs keep the colour of hidden objects but not their location, although the larger ones see place swaps in plain
view and humans detect hidden ones as reliably as colour swaps; the trace of a hidden place swap that survives in
their scores is too weak to overcome a position bias that does not shrink with scale. Models that are to follow
objects through occlusion need a representation of where objects are in the scene, not only in the image, and
their evaluation should report bias and signal separately. The generator, the videos and the evaluation code are
available at \codeurl.

\bibliography{refs}

@article{baillargeon1985object,
  title   = {Object permanence in five-month-old infants},
  author  = {Baillargeon, Ren{\'e}e and Spelke, Elizabeth S. and Wasserman, Stanley},
  journal = {Cognition},
  volume  = {20},
  number  = {3},
  pages   = {191--208},
  year    = {1985},
  publisher={Elsevier}
}

@article{riochet2021intphys,
  title={Intphys 2019: A benchmark for visual intuitive physics understanding},
  author={Riochet, Ronan and Castro, Mario Ynocente and Bernard, Mathieu and Lerer, Adam and Fergus, Rob and Izard, V{\'e}ronique and Dupoux, Emmanuel},
  journal={IEEE Transactions on Pattern Analysis and Machine Intelligence},
  volume={44},
  number={9},
  pages={5016--5025},
  year={2021},
  publisher={IEEE}
}

@article{bordes2025intphys,
  title={Intphys 2: Benchmarking intuitive physics understanding in complex synthetic environments},
  author={Bordes, Florian and Garrido, Quentin and Kao, Justine T and Williams, Adina and Rabbat, Michael and Dupoux, Emmanuel},
  journal={arXiv preprint arXiv:2506.09849},
  year={2025}
}

@article{garrido2025intuitive,
  title={Intuitive physics understanding emerges from self-supervised pretraining on natural videos},
  author={Garrido, Quentin and Ballas, Nicolas and Assran, Mahmoud and Bardes, Adrien and Najman, Laurent and Rabbat, Michael and Dupoux, Emmanuel and LeCun, Yann},
  journal={arXiv preprint arXiv:2502.11831},
  year={2025}
}

@inproceedings{girdhar2020cater,
  title     = {{CATER}: A diagnostic dataset for Compositional Actions and TEmporal Reasoning},
  author    = {Girdhar, Rohit and Ramanan, Deva},
  booktitle = {International Conference on Learning Representations (ICLR)},
  year      = {2020}
}

@inproceedings{yang2025thinking,
  title     = {Thinking in Space: How Multimodal Large Language Models See, Remember, and Recall Spaces},
  author    = {Yang, Jihan and Yang, Shusheng and Gupta, Anjali W. and Han, Rilyn and Fei-Fei, Li and Xie, Saining},
  booktitle = {Proceedings of the IEEE/CVF Conference on Computer Vision and Pattern Recognition (CVPR)},
  year      = {2025}
}

@article{assran2025v,
  title={V-jepa 2: Self-supervised video models enable understanding, prediction and planning},
  author={Assran, Mido and Bardes, Adrien and Fan, David and Garrido, Quentin and Howes, Russell and Muckley, Matthew and Rizvi, Ammar and Roberts, Claire and Sinha, Koustuv and Zholus, Artem and others},
  journal={arXiv preprint arXiv:2506.09985},
  year={2025}
}

@article{bai2025qwen3,
  title={Qwen3-vl technical report},
  author={Bai, Shuai and Cai, Yuxuan and Chen, Ruizhe and Chen, Keqin and Chen, Xionghui and Cheng, Zesen and Deng, Lianghao and Ding, Wei and Gao, Chang and Ge, Chunjiang and others},
  journal={arXiv preprint arXiv:2511.21631},
  year={2025}
}

@article{wang2025internvl3,
  title={Internvl3. 5: Advancing open-source multimodal models in versatility, reasoning, and efficiency},
  author={Wang, Weiyun and Gao, Zhangwei and Gu, Lixin and Pu, Hengjun and Cui, Long and Wei, Xingguang and Liu, Zhaoyang and Jing, Linglin and Ye, Shenglong and Shao, Jie and others},
  journal={arXiv preprint arXiv:2508.18265},
  year={2025}
}

@inproceedings{kwon2023vllm,
  title     = {Efficient Memory Management for Large Language Model Serving with {PagedAttention}},
  author    = {Kwon, Woosuk and Li, Zhuohan and Zhuang, Siyuan and Sheng, Ying and Zheng, Lianmin and Yu, Cody Hao and Gonzalez, Joseph E. and Zhang, Hao and Stoica, Ion},
  booktitle = {Proceedings of the 29th Symposium on Operating Systems Principles (SOSP)},
  year      = {2023}
}

@inproceedings{liu2024mmbench,
  title     = {{MMBench}: Is Your Multi-modal Model an All-around Player?},
  author    = {Liu, Yuan and others},
  booktitle = {European Conference on Computer Vision (ECCV)},
  year      = {2024}
}

@inproceedings{li2024naturalbench,
  title     = {{NaturalBench}: Evaluating Vision-Language Models on Natural Adversarial Samples},
  author    = {Li, Baiqi and others},
  booktitle = {Advances in Neural Information Processing Systems (NeurIPS), Datasets and Benchmarks Track},
  year      = {2024}
}

@article{zhang2024vinoground,
  title={Vinoground: Scrutinizing lmms over dense temporal reasoning with short videos},
  author={Zhang, Jianrui and Cai, Mu and Lee, Yong Jae},
  journal={arXiv preprint arXiv:2410.02763},
  year={2024}
}

@inproceedings{zhao2021calibrate,
  title     = {Calibrate Before Use: Improving Few-Shot Performance of Language Models},
  author    = {Zhao, Zihao and Wallace, Eric and Feng, Shi and Klein, Dan and Singh, Sameer},
  booktitle = {International Conference on Machine Learning (ICML)},
  year      = {2021}
}

@inproceedings{holtzman2021surface,
  title     = {Surface Form Competition: Why the Highest Probability Answer Isn't Always Right},
  author    = {Holtzman, Ari and West, Peter and Shwartz, Vered and Choi, Yejin and Zettlemoyer, Luke},
  booktitle = {Proceedings of the 2021 Conference on Empirical Methods in Natural Language Processing (EMNLP)},
  year      = {2021}
}

@inproceedings{zheng2024large,
  title     = {Large Language Models Are Not Robust Multiple Choice Selectors},
  author    = {Zheng, Chujie and Zhou, Hao and Meng, Fandong and Zhou, Jie and Huang, Minlie},
  booktitle = {International Conference on Learning Representations (ICLR)},
  year      = {2024}
}

@inproceedings{pezeshkpour2024sensitivity,
  title     = {Large Language Models Sensitivity to The Order of Options in Multiple-Choice Questions},
  author    = {Pezeshkpour, Pouya and Hruschka, Estevam},
  booktitle = {Findings of the Association for Computational Linguistics: NAACL},
  year      = {2024}
}

@article{suhas2026onescene,
  title={OneScene-Bench: Do Vision-Language Models Integrate Evidence Across Views?},
  author={Suhas, Swathi and Das, Anurag and Schiele, Bernt and Fischer, Jonas},
  journal={arXiv preprint arXiv:2610.38926},
  year={2026}
}

@article{chen2026triviewbench,
  title={TriViewBench: Controlled Complexity Scaling for Multi-View Structural Reasoning in MLLMs},
  author={Chen, Yu-Yang and Guo, Lan-Zhe},
  journal={arXiv preprint arXiv:2606.26029},
  year={2026}
}

@article{zhang2026multiview,
  title={MultiView-Bench: A Diagnostic Benchmark for World-Centric Multi-View Integration in VLMs},
  author={Zhang, Hantao and Sui, Jinru and Li, Ed and Bergemann, Dirk and Yang, Zhuoran},
  journal={arXiv preprint arXiv:2607.08970},
  year={2026}
}

@article{zhang2026seeing,
  title={Seeing Isn't Knowing: Do VLMs Know When Not to Answer Spatial Questions (and Why)?},
  author={Zhang, Yue and Wang, Zun and Lin, Han and Bitton, Yonatan and Szpektor, Idan and Bansal, Mohit},
  journal={arXiv preprint arXiv:2605.30557},
  year={2026}
}

@inproceedings{thrush2022winoground,
  title     = {Winoground: Probing Vision and Language Models for Visio-Linguistic Compositionality},
  author    = {Thrush, Tristan and Jiang, Ryan and Bartolo, Max and Singh, Amanpreet and Williams, Adina and Kiela, Douwe and Ross, Candace},
  booktitle = {Proceedings of the IEEE/CVF Conference on Computer Vision and Pattern Recognition (CVPR)},
  pages     = {5238--5248},
  year      = {2022}
}

@inproceedings{yuksekgonul2023bags,
  title     = {When and Why Vision-Language Models Behave like Bags-Of-Words, and What to Do About It?},
  author    = {Yuksekgonul, Mert and Bianchi, Federico and Kalluri, Pratyusha and Jurafsky, Dan and Zou, James},
  booktitle = {International Conference on Learning Representations (ICLR)},
  year      = {2023}
}

@inproceedings{kamath2023whatsup,
  title     = {What's ``Up'' with Vision-Language Models? Investigating Their Struggle with Spatial Reasoning},
  author    = {Kamath, Amita and Hessel, Jack and Chang, Kai-Wei},
  booktitle = {Proceedings of the 2023 Conference on Empirical Methods in Natural Language Processing (EMNLP)},
  pages     = {9161--9175},
  year      = {2023}
}

@inproceedings{campbell2024binding,
  title     = {Understanding the Limits of Vision Language Models Through the Lens of the Binding Problem},
  author    = {Campbell, Declan and Rane, Sunayana and Giallanza, Tyler and De Sabbata, Nicol{\`o} and Ghods, Kia and Joshi, Amogh and Ku, Alexander and Frankland, Steven M. and Griffiths, Thomas L. and Cohen, Jonathan D. and Webb, Taylor},
  booktitle = {Advances in Neural Information Processing Systems (NeurIPS)},
  volume    = {37},
  year      = {2024}
}

@article{treisman1980feature,
  title   = {A Feature-Integration Theory of Attention},
  author  = {Treisman, Anne M. and Gelade, Garry},
  journal = {Cognitive Psychology},
  volume  = {12},
  number  = {1},
  pages   = {97--136},
  year    = {1980}
}

\appendix
\section{Two-object dataset with a camera pause}
\label{app:k2}

An earlier dataset varies the timing instead of the number of objects: 4 two-object layout types (wide, staggered,
close, in line) $\times$ 2 timings $\times$ 2 camera paths $\times$ 2 block settings $\times$ 16 history/ending
combinations $=$ 512 videos. \emph{Normal} timing moves the camera at constant speed; \emph{pause16} stops it at the
hiding pose for 16 frames (frames 24--39), so the objects stay hidden longer.

\paragraph{Single-video questions measure answer preference.}
On these videos we first asked each 2B VLM about one video at a time (colours at the start and at the end,
``did either object change?'', and a four-way ``what changed?''). The chosen answer barely depends on the video:
Qwen3-VL-2B picks ``They swapped places'' on all 256 hidden videos, and InternVL3.5-2B answers that something
changed on 500 of 512 videos, changed or not. Both read the colours at the start and at the end correctly in
84--98\% of cases per condition. This motivated the two-video protocol.

\paragraph{Human check.}
Participants answered the same questions on 64 videos (8 per timing $\times$ path $\times$ block setting), each
video played once and then hidden: all colour questions and all change questions were answered correctly, and the
four-way ``what changed'' question in 62 of 64 videos.

\paragraph{V-JEPA~2.}
For each history we ask whether the still continuation is the least surprising of the four endings both for that
history and among the four histories with the same ending (chance about 6\%). With constant camera speed and the
event-aligned readout, this holds for all 16 histories in the visible videos on both paths; with the blocks on, for
7 of 16 histories with the orbit and 1 of 16 with the translation, the same orbit/translation pattern as in the
main dataset.

\section{Implementation details}
\label{app:impl}

\paragraph{Models.}
Table~\ref{tab:models} lists the checkpoints.

\paragraph{Frames and tokens.}
Each video is given as its 64 frames at $512\times512$ in the models' default image preprocessing; a two-video prompt
has about 35k tokens.  Both families encode each frame with 256 visual tokens; the rest of the prompt is the frame labels and the
question.

\paragraph{Precision.}
All VLM scores come from vLLM 0.33 with bf16 weights and activations and an fp32 output layer. With a bf16 output
layer the logits are rounded to steps of 0.125: score gaps took 60 distinct values (fp32: about 1{,}600) and
2.6\% (Qwen3-VL-2B) / 14.6\% (InternVL3.5-2B) of answers were exact ties. Against an independent Hugging Face
Transformers implementation, the vLLM picks agree on 97.4\% (Qwen3-VL-2B) and 93.6\% (InternVL3.5-2B) of 2{,}880
questions; the disagreements are where $|g|\approx0$.

\paragraph{Next-token scoring.}
The two candidates ``Video 1'' and ``Video 2'' share all tokens but the last. One request per question ends with the
shared tokens; the score of each candidate is the log-probability of the shared tokens plus the next-token
log-probability of ``1'' or ``2''. This is the same quantity as scoring each full candidate, and reads the long
video prefix once.

\paragraph{Compute.}
The final VLM runs took 17.7 GPU-hours in total, excluding tests and interrupted runs: 0.9--4.0 per model for the
main set (InternVL3.5-38B on two GPUs) and 0.2--0.8 per model for the one-object wordings, on NVIDIA L4, RTX A6000
and RTX PRO 6000 GPUs.

\section{V-JEPA~2 readout window}
\label{app:vjepa}

The event-aligned window was fixed in preliminary tests, in which the difference in surprise between the changed and
the still video was largest in the first tubelets in which the objects are visible again and close to zero by the end
of the video. Table~\ref{tab:vjepa_readouts} compares it with the mean over all 16 future tubelets. For
hidden changes the two readouts agree: colour swaps are detected on both paths (7--11 of 12 pairs) and place swaps
with the translating camera are not (3--7 of 12). Hidden place swaps with the orbit are detected less often with the
full readout (7--10 instead of 8--11 of 12), and visible place swaps with the translation drop to 6--10 of 12,
because the full readout also averages tubelets in which the change signal has faded.

\section{Human evaluation}
\label{app:human}

Table~\ref{tab:human} gives the participants' accuracy on hidden trials per number of objects and per camera path;
no number of objects and no camera path falls below 95\% for either change. On visible trials participants answered
98.8\% correctly, and they rated 98.2\% of their answers on hidden trials as ``sure''.

\section{Per-condition results}
\label{app:tables}

Table~\ref{tab:main} gives all questions pooled over 1--5 objects, with the accuracy in a single order next to
the two numbers of the main text; Table~\ref{tab:app_k} gives the scores per number of objects (the answers are in Figure~\ref{fig:sizes}).

\begin{table}[!ht]
\centering\small
  \begin{tabular}{l l}
    \toprule
    family & checkpoint \\
    \midrule
    Qwen3-VL                       & Qwen3-VL-2B-Instruct      \\
    \citep{bai2025qwen3}            & Qwen3-VL-8B-Instruct      \\
                                   & Qwen3-VL-30B-A3B-Instruct \\
                                   & Qwen3-VL-32B-Instruct     \\
    \midrule
    InternVL3.5                    & InternVL3\_5-2B-HF        \\
    \citep{wang2025internvl3}     & InternVL3\_5-8B-HF        \\
                                   & InternVL3\_5-38B-HF       \\
    \midrule
    V-JEPA~2                       & ViT-L (0.3B)              \\
    \citep{assran2025v}       &                           \\
    \bottomrule
  \end{tabular}
  \caption{Checkpoints of the evaluated models (Hugging Face names).}
  \label{tab:models}
\end{table}

\begin{table}[!ht]
  \centering\small\setlength{\tabcolsep}{4pt}
\begin{tabular}{@{}l ccccc ccccc@{}}
\toprule
 & \multicolumn{5}{c}{event-aligned (main)} & \multicolumn{5}{c}{all 16 tubelets} \\
\cmidrule(lr){2-6}\cmidrule(l){7-11}
change & 1 & 2 & 3 & 4 & 5 & 1 & 2 & 3 & 4 & 5 \\
\midrule
\multicolumn{11}{@{}l}{\emph{hidden, orbit}} \\
colours & 11 & 8 & 10 & 9 & 10 & 11 & 9 & 11 & 8 & 7 \\
places & 11 & 8 & 10 & 8 & 9 & 7 & 8 & 7 & 10 & 9 \\
\multicolumn{11}{@{}l}{\emph{hidden, translation}} \\
colours & 10 & 9 & 9 & 9 & 10 & 10 & 10 & 11 & 9 & 10 \\
places & 5 & 3 & 3 & 5 & 5 & 3 & 4 & 5 & 5 & 7 \\
\midrule
\multicolumn{11}{@{}l}{\emph{visible, orbit}} \\
colours & 10 & 12 & 12 & 12 & 10 & 10 & 11 & 12 & 11 & 10 \\
places & 12 & 12 & 12 & 12 & 12 & 12 & 12 & 12 & 12 & 11 \\
\multicolumn{11}{@{}l}{\emph{visible, translation}} \\
colours & 12 & 12 & 12 & 12 & 11 & 8 & 11 & 11 & 10 & 10 \\
places & 12 & 12 & 12 & 12 & 11 & 10 & 9 & 8 & 7 & 6 \\
\bottomrule
\end{tabular}

  \caption{V-JEPA~2-L on the set-size series: pairs (of 12) in which the changed video is more surprising than the
  still video with the same history (chance 6), per number of objects. Event-aligned: mean surprise over the first
  4 future tubelets in which the objects are visible after the change (main readout, Table~\ref{tab:vjepa}); all 16
  tubelets: mean over frames 32--63.}
  \label{tab:vjepa_readouts}
\end{table}

\begin{table}[!ht]
  \centering\footnotesize\setlength{\tabcolsep}{3.5pt}
  \begin{tabular}{@{}l ccccc cc@{}}
    \toprule
    & \multicolumn{5}{c}{objects} & \multicolumn{2}{c}{path} \\
    \cmidrule(lr){2-6}\cmidrule(l){7-8}
    hidden & 1 & 2 & 3 & 4 & 5 & orbit & transl. \\
    \midrule
    colours & 97.5 & 100.0 & 95.0 & 95.0 & 97.5 & 97.0 & 97.0 \\
    places  & 100.0 & 95.0 & 97.5 & 100.0 & 97.5 & 99.0 & 97.0 \\
    \bottomrule
  \end{tabular}
  \caption{Human evaluation, hidden trials: \% answered correctly per number of objects and camera path (chance 50\%;
  overall 97.0\% for colours, 98.0\% for places).}
  \label{tab:human}
\end{table}

\begin{table*}[t]
  \centering\small\setlength{\tabcolsep}{3.2pt}
  \begin{tabular}{@{}l@{\hspace{8pt}}rrrrr@{\hspace{14pt}}rrrrr@{\hspace{14pt}}rrrrr@{}}\toprule
 & \multicolumn{5}{c}{colours} & \multicolumn{5}{c}{places} & \multicolumn{5}{c}{both} \\
\cmidrule(lr){2-6}\cmidrule(lr){7-11}\cmidrule(lr){12-16}
objects & 1 & 2 & 3 & 4 & 5 & 1 & 2 & 3 & 4 & 5 & 1 & 2 & 3 & 4 & 5 \\
\midrule
\multicolumn{16}{@{}l}{\emph{hidden (blocks on)}} \\
Qwen 2B & 100.0 & 100.0 & 100.0 & 95.8 & 100.0 & 50.0 & 33.3 & 37.5 & 45.8 & 45.8 & 100.0 & 100.0 & 91.7 & 100.0 & 87.5 \\
Qwen 8B & 100.0 & 100.0 & 100.0 & 87.5 & 100.0 & 45.8 & 83.3 & 83.3 & 62.5 & 66.7 & 100.0 & 100.0 & 100.0 & 79.2 & 95.8 \\
Qwen 30B-A3B & 100.0 & 100.0 & 100.0 & 100.0 & 100.0 & 54.2 & 100.0 & 83.3 & 70.8 & 83.3 & 100.0 & 100.0 & 100.0 & 100.0 & 100.0 \\
Qwen 32B & 100.0 & 100.0 & 100.0 & 100.0 & 100.0 & 54.2 & 100.0 & 95.8 & 95.8 & 70.8 & 100.0 & 100.0 & 100.0 & 100.0 & 100.0 \\
InternVL 2B & 100.0 & 50.0 & 45.8 & 33.3 & 29.2 & 50.0 & 29.2 & 29.2 & 25.0 & 33.3 & 100.0 & 41.7 & 33.3 & 54.2 & 41.7 \\
InternVL 8B & 91.7 & 100.0 & 91.7 & 83.3 & 70.8 & 54.2 & 50.0 & 50.0 & 45.8 & 33.3 & 66.7 & 83.3 & 70.8 & 62.5 & 83.3 \\
InternVL 38B & 91.7 & 100.0 & 100.0 & 100.0 & 100.0 & 45.8 & 66.7 & 75.0 & 58.3 & 54.2 & 91.7 & 100.0 & 100.0 & 100.0 & 95.8 \\
\midrule
\multicolumn{16}{@{}l}{\emph{visible (blocks off)}} \\
Qwen 2B & 100.0 & 100.0 & 100.0 & 100.0 & 100.0 & 54.2 & 100.0 & 95.8 & 100.0 & 95.8 & 100.0 & 100.0 & 100.0 & 100.0 & 100.0 \\
Qwen 8B & 100.0 & 100.0 & 100.0 & 100.0 & 100.0 & 58.3 & 100.0 & 100.0 & 100.0 & 100.0 & 100.0 & 100.0 & 100.0 & 100.0 & 100.0 \\
Qwen 30B-A3B & 100.0 & 100.0 & 100.0 & 100.0 & 100.0 & 58.3 & 100.0 & 100.0 & 100.0 & 100.0 & 100.0 & 100.0 & 100.0 & 100.0 & 100.0 \\
Qwen 32B & 100.0 & 100.0 & 100.0 & 100.0 & 100.0 & 75.0 & 100.0 & 100.0 & 100.0 & 100.0 & 100.0 & 100.0 & 100.0 & 100.0 & 100.0 \\
InternVL 2B & 100.0 & 95.8 & 79.2 & 75.0 & 66.7 & 33.3 & 70.8 & 41.7 & 29.2 & 25.0 & 100.0 & 100.0 & 79.2 & 66.7 & 62.5 \\
InternVL 8B & 100.0 & 100.0 & 100.0 & 100.0 & 100.0 & 75.0 & 100.0 & 100.0 & 87.5 & 100.0 & 100.0 & 100.0 & 100.0 & 100.0 & 100.0 \\
InternVL 38B & 100.0 & 100.0 & 100.0 & 100.0 & 100.0 & 75.0 & 100.0 & 100.0 & 100.0 & 100.0 & 100.0 & 100.0 & 100.0 & 100.0 & 100.0 \\
\bottomrule
\end{tabular}

  \caption{Two-video choice per number of objects: \% of pairs whose scores point to the changed video (24 pairs per
  cell; chance 50\%, above chance from 70.8\%, i.e.\ 17 of 24).}
  \label{tab:app_k}
\end{table*}

\end{document}